# LIVIO: A High-Precision Lidar-Visual-Inertial Odometry via Filtering and Optimization

Bo Dong and Xu Chang

***Abstract*—We propose a synergistic lidar-visual-inertial state estimation system, LIVIO, which achieves high-accuracy and robust localization results. LIVIO is composed of two sub-systems: a lidar-inertial system (LIS) based on Iterated Error-State Kalman Filter and a visual-inertial system (VIS) based on nonlinear optimization. In the prediction stage of LIS, a midpoint integration approach is used to obtain the discrete states and covariance propagation, significantly enhancing pose estimation accuracy. For the update stage, LIS employs normal distribution transform registration coupled with sub-maps for efficient map matching, resulting in lower time consumption. On the other hand, to improve the localization accuracy, VIS strategically integrates LIS odometry as a prior constraint in its factor graph. Another key innovation of ours lies in the novel feature velocity factor, establishing a geometric constraint between the 3D velocity in the camera frame and its corresponding projected 2D velocity on the normalized image plane. This formulation effectively bounds localization drift through physical motion consistency. Finally, we validate our proposed LIVIO on both public and collected datasets. Our method achieves relative pose errors below 0.253 m and time consumption under 60 ms across all datasets, outperforming state-of-the-art localization systems in nearly all evaluated scenarios. The experimental results demonstrate that LIVIO is accurate, robust, real-time, and highly applicable.**

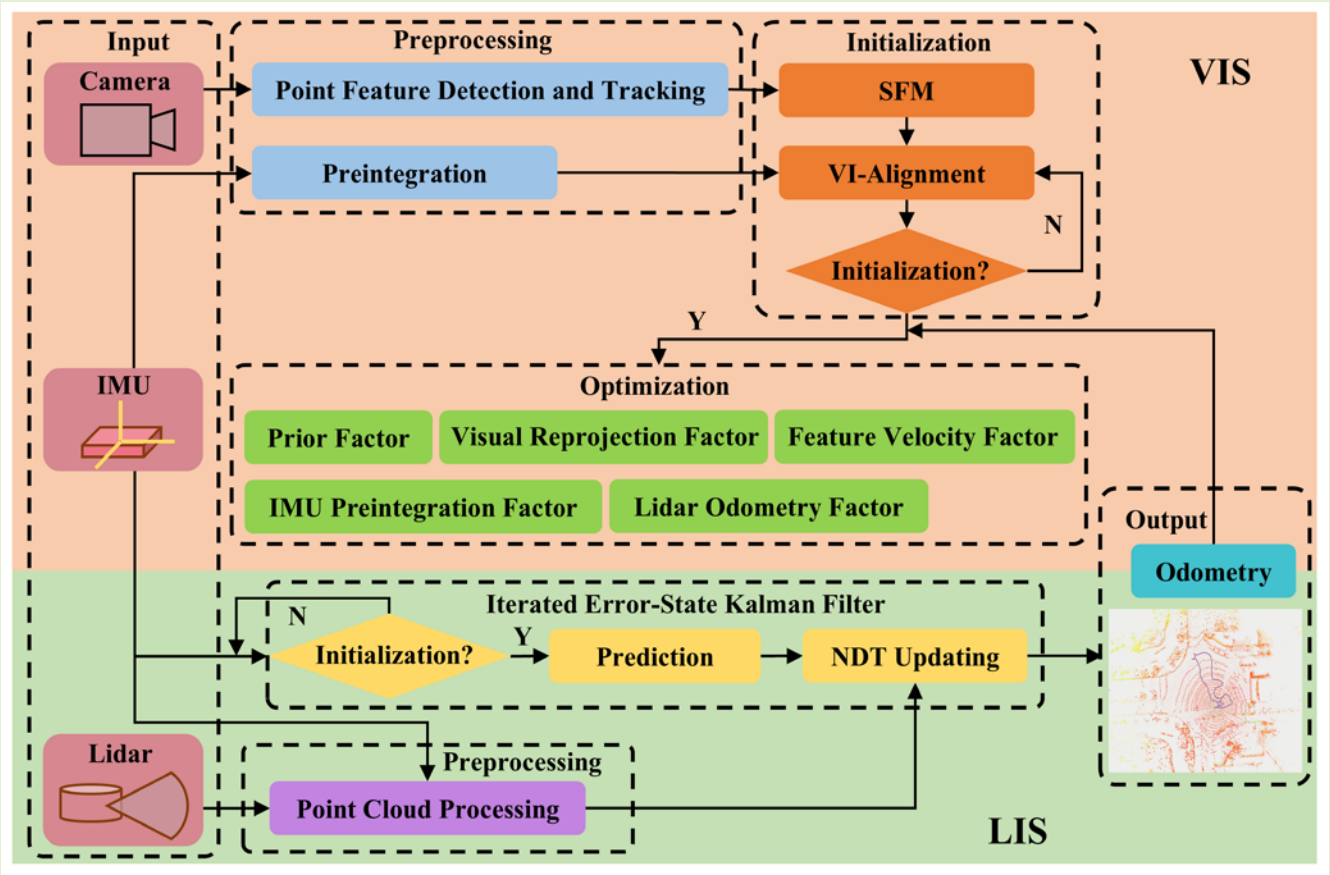

## I. Introduction

Simultaneous localization and mapping (SLAM) serves as a crucial technology for autonomous driving [1], drones [2], and robotics [3], providing real-time ego-motion estimation and environmental mapping for sensor-equipped platforms. In complex real-world scenarios, individual sensors exhibit inherent limitations that motivate multi-sensor fusion strategies [4], [5]. Among prevalent sensing modalities, inertial measurement unit (IMU), cameras, and lidars have been widely applied in SLAM. The IMU delivers high-frequency linear acceleration and angular velocity measurements through direct motion sensing, ensuring reliability in GPS-denied environments. However, inherent sensor noise induces unbounded error drift during prolonged integration. On the other hand, cameras offer a cost-effective solution and contain rich information related to the environmental structure, allowing vision-based SLAM to extract more detailed environmental features. Nevertheless, cameras are more sensitive to illumination changes and textures. Therefore, in low-light or low-texture situations, visual localization may degrade. Lidars can detect accurate depth information and are less sensitive to lighting conditions compared to cameras, yet struggle with specular surfaces and offer sparse feature representation compared to camera-derived point clouds. These complementary characteristics highlight the necessity of heterogeneous sensor fusion. As no single modality guarantees universally robust performance, the synergistic integration of IMU, camera, and lidar measurements has emerged as the prevailing paradigm to achieve centimeter-level accuracy and drift resilience across diverse operational conditions.

Vision-based SLAM has become a predominant approach for six degree-of-freedom (DOF) ego-motion estimation. OKVIS [6] introduces a keyframe-based visual-inertial odometry (VIO), where the frontend utilizes a multi-scale Harris corner detector [7] to identify features and computes BRISK descriptors [8] for data association between frames. The backend performs nonlinear optimization to minimize visual reprojection and IMU errors. However, since OKVIS relies on BRISK descriptors, it results in higher CPU usage during operation. Additionally, the system lacks modules for relocalization and loop closure, which diminishes its robustness in certain cases. On the contrary, VINS-MONO [9], a keyframe-based visual-inertial SLAM (VI-SLAM) system, achieves better localization accuracy and robustness in

Bo Dong is with the Tsinghua Shenzhen International Graduate School, Tsinghua University, Shenzhen 518055, China (e-mail: db19@tsinghua.org.cn).

Xu Chang is with Chenggong Campus, Kunming University of Science and Technology, KunMing 650031, China (e-mail: ppiqiu@126.com)

Table I
THE MATHEMATICAL NOTATIONS AND THEIR DEFINITIONS

| Symbol | Definition |
|---|---|
| $l$ | The lidar frame. |
| $c$ | The camera frame. |
| $b$ | The body frame, also known as the IMU frame. |
| $w$ | The world frame, with its origin set to the position of the IMU at the moment of system initialization. |
| $\mathbf{R}_A^B$, $\mathbf{t}_A^B$, $\mathbf{T}_A^B \in \mathrm{SE}(3)$ | The rotation, translation, and pose of frame $A$ with respect to frame $B$. |
| $\mathbf{v}_A^B$ | The velocity of the origin of frame $A$ viewed in frame $B$. |
| $\boldsymbol{v}$ | The velocity of a feature. |
| $\lambda$ | The inverse depth of a feature. |
| $[\cdot]_\times$ | The skew-symmetric matrix of a 3D vector. |
| $\mathrm{vec}(\cdot)$ | Extracting the imaginary part of a quaternion. |

challenging environments compared to OKVIS by incorporating relocalization and loop closure modules. Additionally, due to automatic initialization and online extrinsic calibration, VINS-MONO has broader applicability in engineering. Nonetheless, because VIO has four unobservable directions, VINS-MONO suffers from cumulative drift over long-term operation. The introduction of VINS-FUSION [10] can partially address this issue by loosely coupling the VIO localization results with GPS data. The inclusion of GPS information helps eliminate the unobservable directions in VIO. However, it is important to note that the fusion of GPS and VIO is highly dependent on the strength of the GPS signal. In environments such as urban canyons or dense forests, GPS signals may suffer from multipath effects, potentially causing VINS-FUSION to degrade to VINS-MONO, which is an undesirable outcome. In addition, ORB-SLAM [11], [12] is a widely recognized visual SLAM system performing localization and constructing sparse maps based on ORB features [13]. However, as the system relies solely on cameras for input, it is highly sensitive to changes in lighting conditions. To mitigate this limitation, ORB-SLAM3 [14] incorporates an IMU. Despite this addition, the system still relies on ORB features, resulting in higher CPU usage compared to VINS-MONO. The systems discussed above are optimization-based VI-SLAM systems. In contrast, RVIO [15] is a filter-based monocular VI-SLAM system. Compared to the previously discussed SLAM systems, it has significantly lower time consumption. Despite this, it still suffers from cumulative drift in long-term localization.

On the other hand, many lidar-based SLAM systems have been proposed for ego-motion estimation and mapping. Compared to vision-based SLAM, Lidar-based methods can construct denser maps of environments. Among these, LeGO-LOAM [16] has been widely applied in ground vehicles due to its lightweight design, employing the Levenberg-Marquardt (L-M) [17] method to optimize extracted plane and edge points. Nevertheless, because it requires the segmentation of ground points, in environments with significant terrain undulations, the lidar may encounter jitter, which may lead to a performance degradation of the method. LIO-SAM [18] partially addresses this issue by avoiding the need for segmentation and clustering of point clouds, unlike LeGO-LOAM. Instead, it directly extracts planar and edge features from de-skewed point clouds, which makes the method less susceptible to terrain height variations. Moreover, LIO-SAM incorporates an IMU for preintegration, further enhancing the accuracy of pose estimation. However, since a larger number of lidar points are extracted, optimization takes more time, potentially leading to an increase in the Relative Pose Error (RPE) of positioning results. LVI-SAM [19], a lidar-inertial SLAM (LI-SLAM) system, builds upon LIO-SAM by tightly fusing the results of VINS-MONO, aiming to complement the outputs of both systems. Nonetheless, because VINS-MONO is sensitive to scene texture, poor performance from VINS-MONO can lead to a degradation in the localization performance of LVI-SAM. Furthermore, both LIO-SAM and LVI-SAM extract feature points based on the scanning method of mechanical lidars, so their feature extraction methods may not be well-suited for solid-state lidars. Similar to LVI-SAM, LINS [20] is also a scan-to-map-based method. The key difference is that LINS relies on filtering, whereas LVI-SAM uses an optimization-based approach. It is important to note that, although LINS has lower time consumption compared to optimization-based methods, it still faces the same challenges as LVI-SAM due to the need for feature extraction. Specifically, the feature extraction module is designed for mechanical lidars and is not compatible with solid-state lidars. $I^2$EKF-LO [21] is a lidar odometry based on Iterative Extended Kalman Filter (IEKF), primarily designed to deal with the impact of motion distortion in point clouds on the observation equation. This approach not only iterates over the observation equation but also leverages state updates to iteratively mitigate motion distortion in lidar point clouds. On the other hand, because the system does not incorporate additional sensors, its performance may degrade in harsh environments, such as rain or fog, where the lidar is unable to detect sufficient point clouds.

Overall, neither vision-based SLAM nor lidar-based SLAM can solve localization tasks in all scenarios. Therefore, in this paper, we propose a lidar-visual-inertial state estimator called LIVIO that fuses IMU data, images, and point clouds to address the aforementioned challenges. The main contributions of this paper are as follows:

1) An LI-SLAM system based on the Iterated Error-State Kalman Filter (IESKF), where the prediction stage is formulated using midpoint integration, and the update stage is modeled using normal distribution transform (NDT) registration.
2) A loosely coupled approach that combines LI-SLAM and VI-SLAM, where the output of the lidar odometry serves

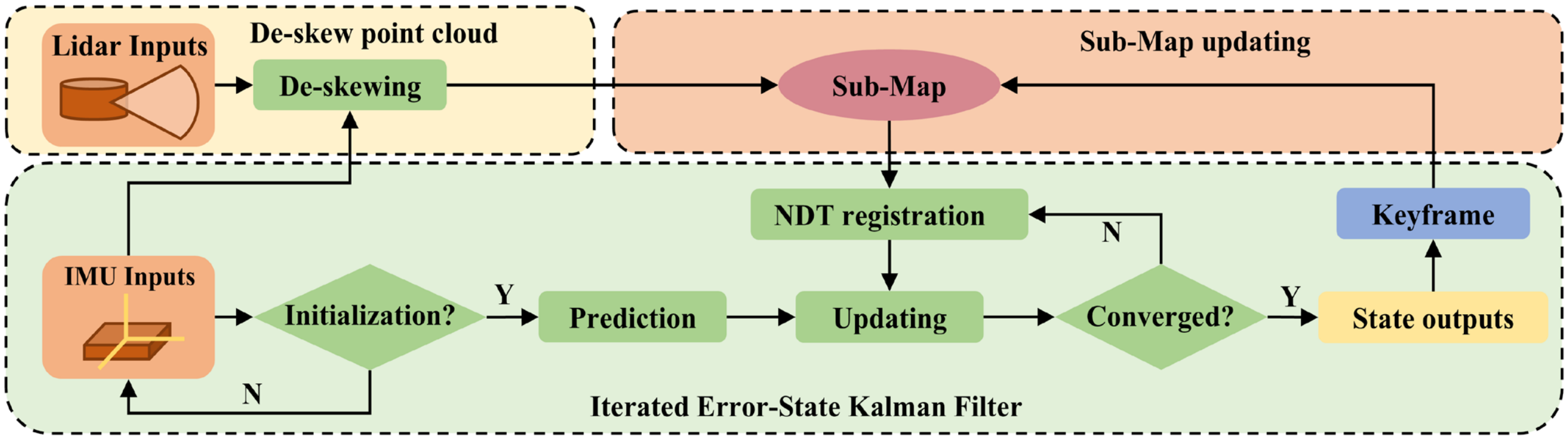

Fig. 1. The system structure of the proposed LI-SLAM based on IESKF.

as a factor in the VI-SLAM factor graph, and is subsequently incorporated into the nonlinear optimization along with other factors.

3) We propose a method to relate the 3D velocity of features in the camera frame to their 2D velocity on the normalized plane, and incorporate this relationship into the VI-SLAM factor graph. To the best of our knowledge, we are the first system to incorporate the feature velocity factor into the factor graph of a VI-SLAM system.

The rest of this article is organized as follows. Section II introduces all notations of our system. The proposed system is described in Section III in detail. Section IV conducts experiments. Finally, conclusions are given in Section V.

## II. NOTATIONS

For clarity of methodology exposition, all mathematical notations employed in this work are systematically summarized in Table I, which serves as a centralized reference for symbolic conventions throughout the theoretical derivation and algorithmic implementation sections. Also, given a quaternion with the real part $s$ and the imaginary part $\boldsymbol{q}$, the Left Quaternion Multiplication Matrix is defined as:

$$\mathcal{L}\left(\begin{bmatrix} s \\ \boldsymbol{q} \end{bmatrix}\right) = \begin{bmatrix} s & -\boldsymbol{q}^{\mathrm{T}} \\ \boldsymbol{q} & s\mathbf{I} + [\boldsymbol{q}]_{\times} \end{bmatrix}. \tag{1}$$

## III. METHODOLOGY

### *A. Overview*

Our system consists of two main components: LI-SLAM and VI-SLAM. The LI-SLAM, a lidar odometry based on IESKF, is divided into three stages: initialization, prediction, and update. In the initialization stage, we perform static initialization using accelerometer and gyroscope measurements, after which the system can begin state estimation. In the prediction stage, we model the IMU kinematics using midpoint integration, which provides more accurate results compared to Euler integration. Meanwhile, we maintain a real-time point cloud sub-map. Incoming lidar point clouds are aligned with the sub-map and used for its update, serving as the observation input for NDT registration in the update stage of the IESKF. For the VI-SLAM, we use VINS-MONO as the base framework, which integrates lidar odometry and feature point velocity into the factor graph and jointly performs backend optimization with visual reprojection and IMU preintegration factors. Since the lidar provides accurate depth measurements, lidar odometry can offer precise position and rotation observations to VI-SLAM. Furthermore, by incorporating feature point velocities, VI-SLAM can constrain errors caused by features, improving positioning accuracy. In summary, our system characterizes a loosely coupled design between LI-SLAM and VI-SLAM. This ensures that if one system fails, the other can still function normally, greatly enhancing system robustness. Moreover, the fusion of multiple sensor modalities significantly improves localization accuracy compared to existing SLAM frameworks.

### *B. The LI-SLAM Based on IESKF*

As illustrated in Fig. 1, the inputs to LI-SLAM are lidar point clouds and IMU measurements. Since lidar-scanned point clouds are subject to motion distortion, each frame must undergo de-skewing. We adopt the de-skewing approach used in LVI-SAM, which accounts only for distortion caused by rotational motion. Specifically, it leverages IMU angular velocity to transform the point cloud to the start time of each frame.

In addition to being used for point cloud de-skewing, IMU measurements are also essential for initializing the LI-SLAM system. To elaborate on the initialization process, we first present the IMU measurement model,

$$\tilde{\boldsymbol{a}}_b = \mathbf{R}_w^b(\boldsymbol{a}_w - \boldsymbol{g}_w) + \boldsymbol{b}_a + \boldsymbol{n}_a, \tag{2}$$

$$\tilde{\boldsymbol{\omega}}_b = \boldsymbol{\omega}_b + \boldsymbol{b}_g + \boldsymbol{n}_g, \tag{3}$$

where $\boldsymbol{a}_w$ denotes the acceleration of the IMU in the world frame and $\boldsymbol{g}_w$ is the gravitational acceleration in the world frame. $\tilde{\boldsymbol{a}}_b$ and $\tilde{\boldsymbol{\omega}}_b$ are the accelerometer and gyroscope measurements, and $\boldsymbol{n}_a$ and $\boldsymbol{n}_g$ are the Gaussian white noise of accelerometer and gyroscope measurements, respectively. Acceleration bias $\boldsymbol{b}_a$ and gyroscope bias $\boldsymbol{b}_g$ are modeled as random walk.

*1) Static Initialization:* Upon system startup, the mean values of the accelerometer and gyroscope readings, $\overline{\boldsymbol{d}}_{acc}$ and $\overline{\boldsymbol{d}}_{gyr}$, are calculated during the stationary period. We assume that the *z* axis of the world frame of VI-SLAM is oriented vertically upward and then we can calculate $\mathbf{R}_b^w$ according to $\overline{\boldsymbol{d}}_{acc}$ and $\boldsymbol{n}_w = [0 \quad 0 \quad 1]^{\mathrm{T}}$. Additionally, it is important to note that since the lidar may have different orientations in real-world scenarios, after calculating $\mathbf{R}_b^w$, we must rotate its yaw angle to zero degrees. This ensures that the world frame of LI-SLAM remains consistent with the orientation of the lidar. Then, the initial values of $\boldsymbol{b}_a$ and $\boldsymbol{b}_g$ are obtained using the following equation,

$$\overline{\boldsymbol{b}}_a = \mathbf{R}_w^b \boldsymbol{g}_w + \overline{\boldsymbol{d}}_{acc}, \tag{4}$$

$$\overline{\boldsymbol{b}}_g = \overline{\boldsymbol{d}}_{gyr}. \tag{5}$$

*2) Error State Covariance Prediction:* Once the initialization stage is completed, the IESKF proceeds to the prediction stages. We describe the system using the true state $\boldsymbol{x}_t$, nominal state $\boldsymbol{x}$, and error state $\delta\boldsymbol{x}$, which have the following relationships:

$$\boldsymbol{x}_t = \boldsymbol{x} \oplus \delta\boldsymbol{x}. \tag{6}$$

The error state of our system at the time *k* is

$$\delta\boldsymbol{x}_k = [\delta\mathbf{t}_k \quad \delta\boldsymbol{\theta}_k \quad \delta\mathbf{v}_k \quad \delta\boldsymbol{b}_{a_k} \quad \delta\boldsymbol{b}_{g_k}]^{\mathrm{T}}. \tag{7}$$

Except for the rotation, the error state in (6) is suitable for the normal adding operation. However, the error state of rotation is different

$$\mathbf{q}_t = \mathbf{q} \otimes \mathbf{q}\{\delta\boldsymbol{\theta}\}, \tag{8}$$

where $\otimes$ represents the quaternion multiplication operation, and $\mathbf{q}\{\delta\boldsymbol{\theta}\}$ is the quaternion corresponding to the rotation $\delta\boldsymbol{\theta}$. It should be noted that the above states are expressed in the body frame with respect to the world frame. During the update stage, the lidar point clouds are also transformed from the lidar frame to the body frame using the extrinsic parameter $\mathbf{R}_l^b$ and $\mathbf{t}_l^b$. This ensures that all states are represented from the body frame to the world frame.

We consider using midpoint integration to construct the discrete-time model equations, which can be found in [22] in detail. The results are as follows,

$$
\begin{aligned}
\begin{bmatrix} \delta\mathbf{t}_{k+1} \\ \delta\boldsymbol{\theta}_{k+1} \\ \delta\mathbf{v}_{k+1} \\ \delta\boldsymbol{b}_{a_{k+1}} \\ \delta\boldsymbol{b}_{g_{k+1}} \end{bmatrix}
&= \begin{bmatrix}
\mathbf{I} & f_{01} & \mathbf{I}\Delta t & f_{03} & f_{04} \\
\mathbf{0} & f_{11} & \mathbf{0} & \mathbf{0} & -\mathbf{I}\Delta t \\
\mathbf{0} & f_{21} & \mathbf{I} & f_{23} & f_{24} \\
\mathbf{0} & \mathbf{0} & \mathbf{0} & \mathbf{I} & \mathbf{0} \\
\mathbf{0} & \mathbf{0} & \mathbf{0} & \mathbf{0} & \mathbf{I}
\end{bmatrix}
\begin{bmatrix} \delta\mathbf{t}_k \\ \delta\boldsymbol{\theta}_k \\ \delta\mathbf{v}_k \\ \delta\boldsymbol{b}_{a_k} \\ \delta\boldsymbol{b}_{g_k} \end{bmatrix} \\
&+ \begin{bmatrix}
v_{00} & v_{01} & v_{02} & v_{03} & \mathbf{0} & \mathbf{0} \\
\mathbf{0} & v_{11} & \mathbf{0} & v_{13} & \mathbf{0} & \mathbf{0} \\
\dfrac{\mathbf{R}_{b_k}^w \Delta t}{2} & v_{21} & \dfrac{\mathbf{R}_{b_{k+1}}^w \Delta t}{2} & v_{23} & \mathbf{0} & \mathbf{0} \\
\mathbf{0} & \mathbf{0} & \mathbf{0} & \mathbf{0} & \mathbf{I}\Delta t & \mathbf{0} \\
\mathbf{0} & \mathbf{0} & \mathbf{0} & \mathbf{0} & \mathbf{0} & \mathbf{I}\Delta t
\end{bmatrix}
\begin{bmatrix} \boldsymbol{n}_{a_k} \\ \boldsymbol{n}_{g_k} \\ \boldsymbol{n}_{a_{k+1}} \\ \boldsymbol{n}_{g_{k+1}} \\ \boldsymbol{n}_{b_a} \\ \boldsymbol{n}_{b_g} \end{bmatrix},
\end{aligned} \tag{9}
$$

where

$$
\begin{cases}
f_{01} = \dfrac{\Delta t}{2} f_{21} = -\dfrac{1}{4}\mathbf{R}_{b_k}^w \left[\tilde{\boldsymbol{a}}_{b_k} - \boldsymbol{b}_{a_k}\right]_\times \Delta t^2 \\
-\dfrac{1}{4}\mathbf{R}_{b_{k+1}}^w \left[\tilde{\boldsymbol{a}}_{b_{k+1}} - \boldsymbol{b}_{a_k}\right]_\times \left[\mathbf{I} - \left[\dfrac{\tilde{\boldsymbol{\omega}}_{b_k} + \tilde{\boldsymbol{\omega}}_{b_{k+1}}}{2} - \boldsymbol{b}_{g_k}\right]_\times \Delta t\right]\Delta t^2, \\
f_{03} = \dfrac{\Delta t}{2} f_{23} = -\dfrac{1}{4}(\mathbf{R}_{b_k}^w + \mathbf{R}_{b_{k+1}}^w)\Delta t^2, \\
f_{04} = \dfrac{\Delta t}{2} f_{24} = \dfrac{1}{4}\mathbf{R}_{b_{k+1}}^w \left[\tilde{\boldsymbol{a}}_{b_{k+1}} - \boldsymbol{b}_{a_k}\right]_\times \Delta t^3, \\
f_{11} = \mathbf{I} - \left[\dfrac{\tilde{\boldsymbol{\omega}}_{b_k} + \tilde{\boldsymbol{\omega}}_{b_{k+1}}}{2} - \boldsymbol{b}_{g_k}\right]_\times \Delta t, \\
v_{00} = \dfrac{1}{4}\mathbf{R}_{b_k}^w \Delta t^2, \\
v_{01} = v_{03} = \dfrac{\Delta t}{2} v_{21} = \dfrac{\Delta t}{2} v_{23} \\
= -\dfrac{1}{8}\mathbf{R}_{b_{k+1}}^w \left[\tilde{\boldsymbol{a}}_{b_{k+1}} - \boldsymbol{b}_{a_k}\right]_\times \Delta t^3, \\
v_{02} = \dfrac{1}{4}\mathbf{R}_{b_{k+1}}^w \Delta t^2, \\
v_{11} = v_{13} = \dfrac{\mathbf{I}\Delta t}{2}
\end{cases} \tag{10}
$$

We can rewrite (9) as

$$
\begin{aligned}
&\delta\boldsymbol{x}_{k+1} = \mathbf{F}_k \delta\boldsymbol{x}_k + \mathbf{V}_k \boldsymbol{n}_k, \boldsymbol{n}_k \sim N(0, \mathbf{Q}_k), \\
&\mathbf{Q}_k = \mathrm{diag}(\boldsymbol{\sigma}_a^2\mathbf{I} \quad \boldsymbol{\sigma}_g^2\mathbf{I} \quad \boldsymbol{\sigma}_a^2\mathbf{I} \quad \boldsymbol{\sigma}_g^2\mathbf{I} \quad \boldsymbol{\sigma}_{b_a}^2\mathbf{I} \quad \boldsymbol{\sigma}_{b_g}^2\mathbf{I}).
\end{aligned} \tag{11}
$$

According to (11), the covariance of the states at time *k* can be obtained by

$$\mathbf{P}_{k+1} = \mathbf{F}_k \mathbf{P}_k \mathbf{F}_k^{\mathrm{T}} + \mathbf{V}_k \mathbf{Q}_k \mathbf{V}_k^{\mathrm{T}}. \tag{12}$$

*3) NDT Registration:* Since LI-SLAM predominantly operates in large-scale outdoor environments, lidar point clouds captured significantly earlier than the current frame demonstrate minimal impact on NDT registration accuracy. To optimize computational efficiency, we implement a sliding window-based sub-map strategy that retains only the *N* most recent point cloud frames. This dynamic sub-map is continuously updated during system operation to maintain real-time performance. Assuming a de-skewed point cloud $\mathbf{p}_j$, after being transformed by $\mathbf{R}_l^w$ and $\mathbf{t}_l^w$, falls into the *i*-th voxel, with the statistical metrics of the voxel being the mean $\boldsymbol{\mu}_i$ and variance $\boldsymbol{\Sigma}_i$, the residual for the voxel is

$$\boldsymbol{e}_i = \mathbf{R}_l^w \mathbf{p}_j + \mathbf{t}_l^w - \boldsymbol{\mu}_i. \tag{13}$$

To solve for the rotation and translation, a weighted least squares problem is formulated as

$$(\mathbf{R}_l^w, \mathbf{t}_l^w)^* = \underset{\mathbf{R}_l^w, \mathbf{t}_l^w}{\arg\min} \sum_i (\boldsymbol{e}_i^T \boldsymbol{\Sigma}_i^{-1} \boldsymbol{e}_i). \tag{14}$$

The incremental equation of (14) is given by

$$\sum_i (\mathbf{J}_i^T \boldsymbol{\Sigma}_i^{-1} \mathbf{J}_i)\Delta\boldsymbol{x} = -\sum_i \mathbf{J}_i^T \boldsymbol{\Sigma}_i^{-1} \boldsymbol{e}_i. \tag{15}$$

$\mathbf{J}_i$ is the Jacobian matrix of the residuals with respect to the states. During the update stage, we use the quaternion representation for rotation, that is,

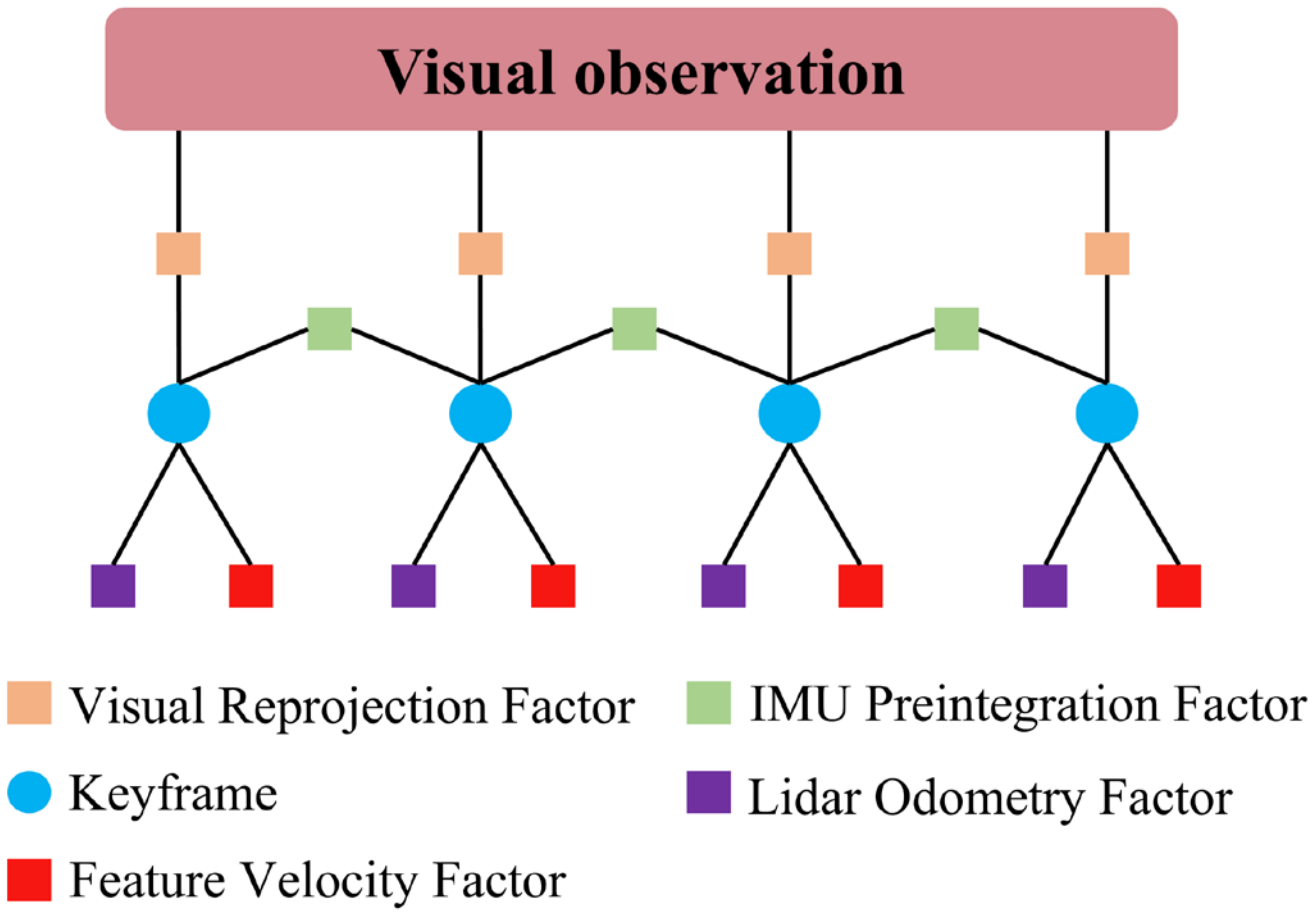

Fig. 2. The factor graph illustration of VI-SLAM.

$$\begin{aligned} \frac{\partial \boldsymbol{e}_i}{\partial \mathbf{q}} &= \frac{\partial(\mathbf{q} \otimes \mathbf{p}_j \otimes \mathbf{q}^*)}{\partial \mathbf{q}} \\ &= 2\left[ s\mathbf{p}_j + [\boldsymbol{q}]_\times \mathbf{p}_j \quad \boldsymbol{q}^{\mathrm{T}} \mathbf{p}_j \mathbf{I} + \boldsymbol{q}\mathbf{p}_j^{\mathrm{T}} - \mathbf{p}_j \boldsymbol{q}^{\mathrm{T}} - s[\mathbf{p}_j]_\times \right]. \end{aligned} \tag{16}$$

Meanwhile, the Jacobian for translation has a more compact form, that is,

$$\frac{\partial \boldsymbol{e}_i}{\partial \mathbf{t}_l^w} = \mathbf{I}. \tag{17}$$

*4) State Update of IESKF:* According to [23], the update stage of the IESKF is treated as an iterative process. For the $n$-th iteration at time step $k$, we have

$$\begin{aligned} \mathbf{S}_{k,n} &= \mathbf{H}_{k,n} \mathbf{J}_{k,n}^{-1} \mathbf{P}_{k|k-1} \mathbf{J}_{k,n}^{-\mathrm{T}} \mathbf{H}_{k,n}^{\mathrm{T}} + \mathbf{W}, \\ \mathbf{K}_{k,n} &= \mathbf{J}_{k,n}^{-1} \mathbf{P}_{k|k-1} \mathbf{J}_{k,n}^{-\mathrm{T}} \mathbf{H}_{k,n}^{\mathrm{T}} \mathbf{S}_{k,n}^{-1}, \\ \delta\hat{\boldsymbol{x}}_{k|k,n} &= \left( \mathbf{K}_{k,n} \mathbf{H}_{k,n} - \mathbf{I} \right) \mathbf{J}_{k,n}^{-1} (\hat{\boldsymbol{x}}_{k|k,n} - \hat{\boldsymbol{x}}_{k|k-1}) \\ &\quad + \mathbf{K}_{k,n} \left( z_k - h(\hat{\boldsymbol{x}}_{k|k-1}) \right), \\ \hat{\boldsymbol{x}}_{k|k,n+1} &= \hat{\boldsymbol{x}}_{k|k,n} \oplus \delta\hat{\boldsymbol{x}}_{k|k,n}. \end{aligned} \tag{18}$$

In the above expression, $h(\cdot)$ is the observation function obtained through NDT registration. $\mathbf{W}$ represents the observation error, which is equal to the voxel variance $\boldsymbol{\Sigma}$ and

$$\mathbf{H}_k = \frac{\partial h}{\partial \boldsymbol{x}_{t,k}} \frac{\partial \boldsymbol{x}_{t,k}}{\partial \delta \boldsymbol{x}_k}, \tag{19}$$

$$\begin{aligned} \mathbf{J}_{k,n} &= \left[ \mathbf{I} \quad \mathbf{I} - \frac{1}{2} \left[ \delta\boldsymbol{\theta}_{k,n} \right]_\times \quad \mathbf{I} \quad \mathbf{I} \quad \mathbf{I} \right], \\ \delta\boldsymbol{\theta}_{k,n} &= 2 \cdot \mathrm{vec}(\mathbf{q}_{k,0}^{-1} \otimes \mathbf{q}_{k,n}). \end{aligned} \tag{20}$$

If the iteration exit condition is met, that is, $\delta\hat{\boldsymbol{x}}_{k|k,n+1} < \varepsilon$, the loop can be terminated, and the posterior covariance of the states can be calculated by

$$\mathbf{P}_{k|k,n} = (\mathbf{I} - \mathbf{K}_{k,n} \mathbf{H}_{k,n}) \mathbf{J}_{k,n}^{-1} \mathbf{P}_{k|k-1} \mathbf{J}_{k,n}^{-\mathrm{T}}. \tag{21}$$

It is noteworthy that state updates during iteration inherently induce variations in NDT registration outcomes across successive iterations. This dynamic characteristic consequently leads to iteration-dependent observation equation formulations. Therefore, to simplify the computation, (18) can be simplified, with the detailed procedure described in [24].

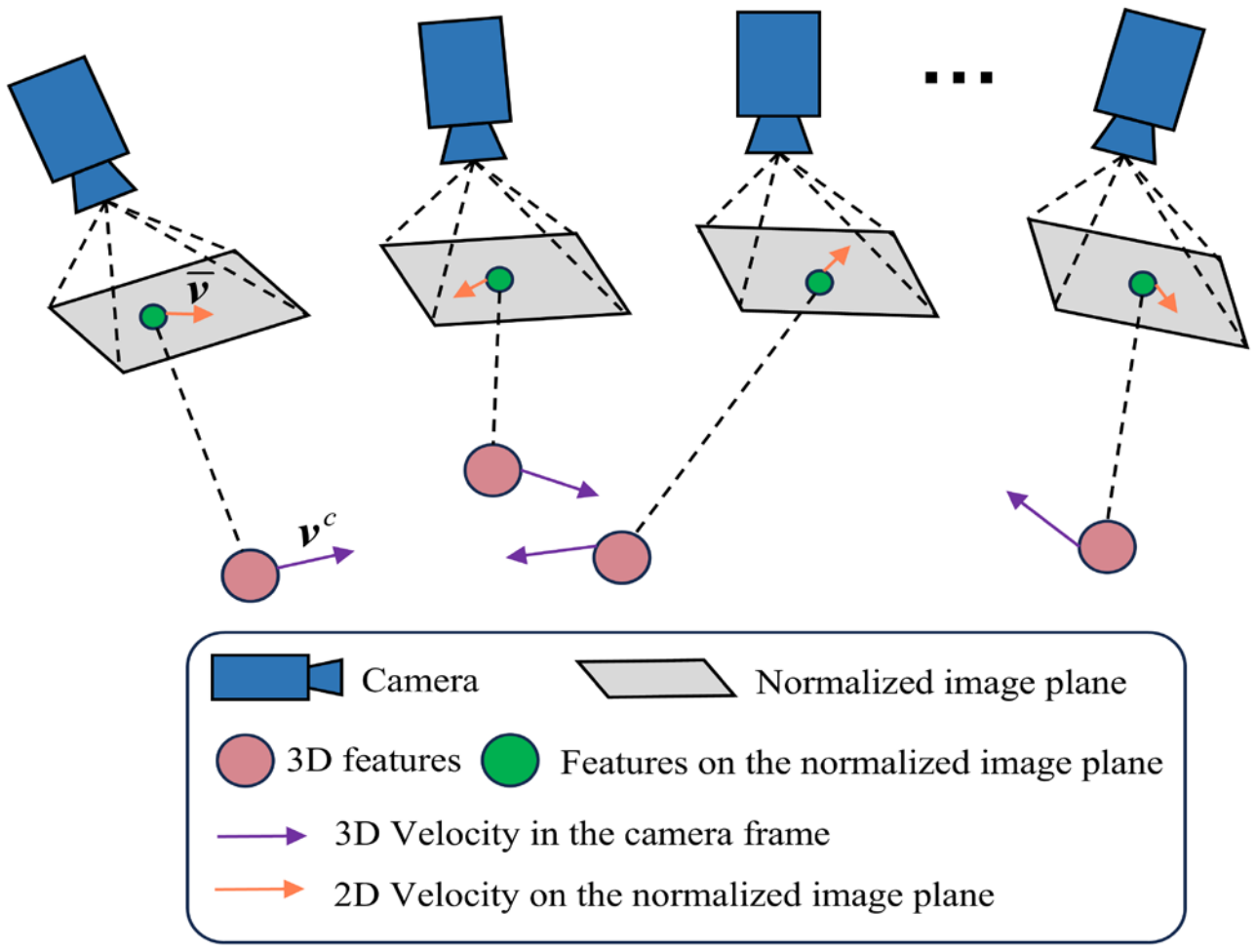

Fig. 3. An illustration of the velocity relationship.

## *C. The Lidar Odometry Factor of VI-SLAM*

As mentioned previously, the performance of visual SLAM is heavily influenced by environments. In challenging scenarios such as low-light environments or texture-deprived settings, the accuracy of VI-SLAM systems can substantially deteriorate due to insufficient feature correspondences. To address this limitation, the integration of lidar observations presents an effective multimodal solution. Unlike visual-based systems that rely on ambient illumination, lidar measurements are primarily determined by object reflectivity, a physical property that often remains stable even in visually degraded environments. Our proposed framework establishes a loosely coupled fusion mechanism between LI-SLAM and VI-SLAM by introducing lidar-derived localization estimates as additional constraints within the VI-SLAM factor graph optimization, as shown in Fig. 2.

We choose VINS-MONO as our VI-SLAM framework due to its strong robustness in engineering applications. Since the lidar odometry timestamps may not align with the keyframe timestamps, pose interpolation is required when integrating the lidar odometry into the factor graph. Assuming the odometry pose at time $t_k$ is $\tilde{\mathbf{T}}_{b_k}^w$, and the two nearest adjacent visual keyframe timestamps are $t_{k-1}$ and $t_{k+1}$, with corresponding poses $\tilde{\mathbf{T}}_{b_{k-1}}^w$ and $\tilde{\mathbf{T}}_{b_{k+1}}^w$, the interpolation factor is given by

$$g = \frac{t_k - t_{k-1}}{t_{k+1} - t_{k-1}}. \tag{22}$$

Therefore, the form of translation interpolation is as follows,

$$\mathbf{t}_{b_k}^w = (1 - g) \mathbf{t}_{b_{k-1}}^w + g \mathbf{t}_{b_{k+1}}^w. \tag{23}$$

When handling rotational transformations, which inherently lie on the SO(3) manifold, we employ the Spherical Linear Interpolation (SLERP) [25]. This mathematically rigorous interpolation scheme preserves the geometric properties of rotation groups, formally defined as

$$\mathbf{q}_{b_k}^w = \underbrace{\frac{\sin((1-g)\varphi)}{\sin(\varphi)}}_{g_1} \mathbf{q}_{b_{k-1}}^w + \underbrace{\frac{\sin(g\varphi)}{\sin(\varphi)}}_{g_2} \mathbf{q}_{b_{k+1}}^w, \tag{24}$$

Table II
COMPARISON OF RPE (RMSE) IN ESTIMATED TRAJECTORIES FROM FIVE ALGORITHMS ON M2DGR DATASET

| Sequence (m) | *gate_01* | *gate_02* | *gate_03* | *rotation_01* | *rotation_02* | *street_03* | *street_04* | *street_05* | *street_06* |
| --- | --- | --- | --- | --- | --- | --- | --- | --- | --- |
| **LIO-SAM** | 0.2137 | 0.1772 | 0.1486 | 0.4799 | 0.4287 | 0.4335 | 0.1825 | 0.1828 | 0.1832 |
| **LVI-SAM** | 0.4627 | 0.4459 | 0.3700 | 1.2522 | 1.1416 | 1.2864 | 0.5263 | 0.4325 | 0.6976 |
| **LINS** | 0.1696 | 0.1458 | 0.1628 | 0.2516 | 0.2655 | **0.2270** | **0.1641** | 0.2167 | 0.1917 |
| **$I^2$EKF-LO** | 0.1452 | 0.1439 | 0.1395 | 0.2477 | 0.2569 | 0.2550 | 0.1809 | 0.1838 | 0.1845 |
| **LIVIO<br>(only LI-SLAM)** | **0.1450** | **0.1420** | **0.1366** | **0.2287** | **0.2415** | 0.2528 | 0.1790 | **0.1819** | **0.1825** |

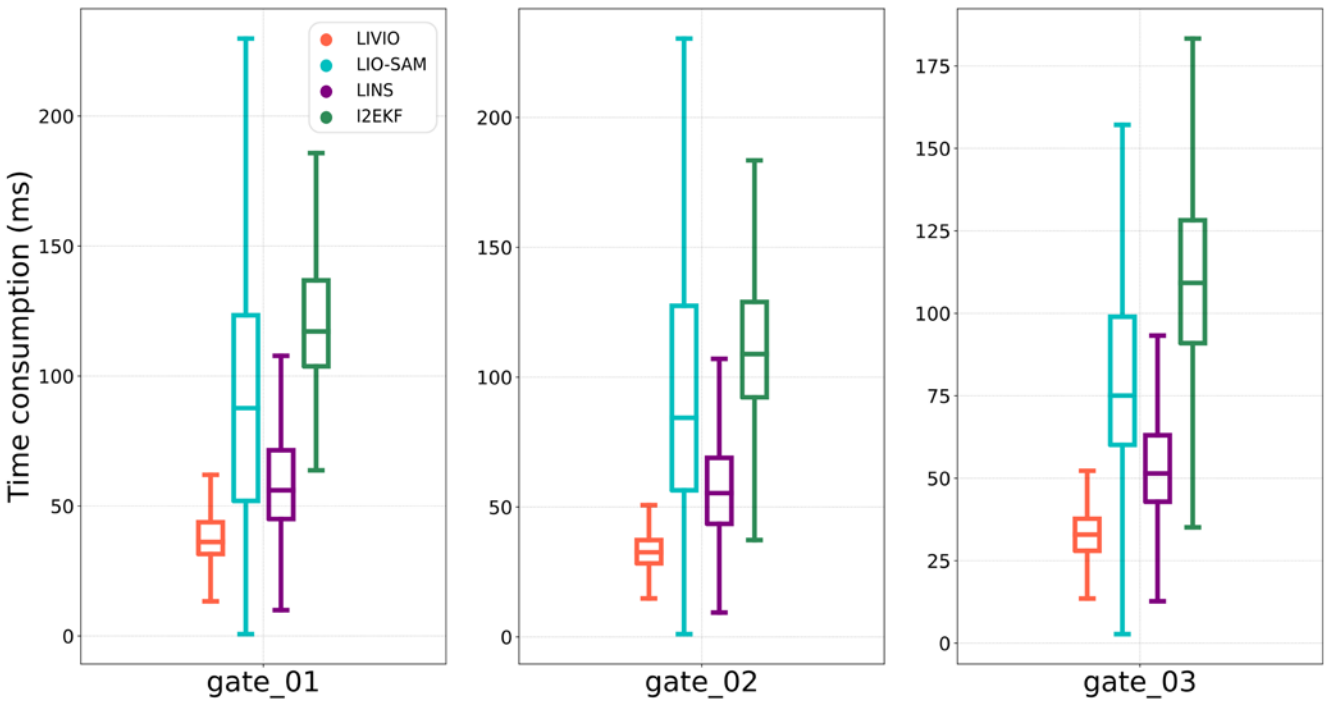

Fig. 4. The time consumption of four LI-SLAM systems.

where $\varphi$ is the angle between $\mathbf{q}_{b_{k-1}}^{w}$ and $\mathbf{q}_{b_{k+1}}^{w}$.

We can then construct the odometry residual as follows,

$$r_{odom,k} = \begin{bmatrix} \mathbf{t}_{b_k}^{w} - \tilde{\mathbf{t}}_{b_k}^{w} \\ 2 \cdot \text{vec}(\tilde{\mathbf{q}}_{b_k}^{w\,-1} \otimes \mathbf{q}_{b_k}^{w}) \end{bmatrix}. \tag{25}$$

The corresponding jacobian is

$$\mathbf{J}_{odom,k} = \begin{bmatrix} \dfrac{\partial r_{odom,k}}{\partial \mathbf{t}_{b_{k-1}}^{w}} & \dfrac{\partial r_{odom,k}}{\partial \mathbf{q}_{b_{k-1}}^{w}} & \dfrac{\partial r_{odom,k}}{\partial \mathbf{t}_{b_{k+1}}^{w}} & \dfrac{\partial r_{odom,k}}{\partial \mathbf{q}_{b_{k+1}}^{w}} \end{bmatrix}, \tag{26}$$

where

$$\begin{aligned}
\frac{\partial r_{odom,k}}{\partial \mathbf{t}_{b_{k-1}}^{w}} &= (1-g)\mathbf{I}, \\
\frac{\partial r_{odom,k}}{\partial \mathbf{q}_{b_{k-1}}^{w}} &= g_1 \mathcal{L}\left[\tilde{\mathbf{q}}_{b_k}^{w\,-1} \otimes \mathbf{q}_{b_{k-1}}^{w}\right], \\
\frac{\partial r_{odom,k}}{\partial \mathbf{t}_{b_{k-1}}^{w}} &= g\mathbf{I}, \\
\frac{\partial r_{odom,k}}{\partial \mathbf{q}_{b_{k+1}}^{w}} &= g_2 \mathcal{L}\left[\tilde{\mathbf{q}}_{b_k}^{w\,-1} \otimes \mathbf{q}_{b_{k+1}}^{w}\right].
\end{aligned} \tag{27}$$

The residuals and jacobians calculated from (25) and (26) can then be used to add an odometry factor to the Ceres solver [26] to improve the accuracy of the pose compared to VINS-MONO.

## *D. The Feature Velocity Factor of VI-SLAM*

In VI-SLAM systems, visual features play a pivotal role as they encapsulate the structural semantics of the operational environment. The exploitation of these visual features enables VI-SLAM to achieve enhanced pose estimation accuracy through nonlinear optimization. This optimization process principally involves refining feature inverse depths by constructing geometric reprojection residuals between consecutive frames. However, such geometric constraints alone prove insufficient for robust localization in degenerate environments, as they fundamentally model static environmental observations. Notably, the motion dynamics of visual features contain valuable information that simultaneously encodes inter-frame feature displacement and establishes connections between 3D scene flow and 2D velocity. Integrating these kinematic observations into the factor graph optimization yields substantial performance improvements for VI-SLAM systems.

The inherent kinematic coupling between feature motion and camera motion necessitates prior estimation of the ego-velocity of the camera for reliable feature motion analysis. The VINS-MONO system optimizes states from the body frame to the world frame, and the relationship between the body velocity and the camera velocity is as follows,

$$\mathbf{v}_c^w = \mathbf{v}_b^w + \left[\mathbf{R}_b^w \tilde{\boldsymbol{\omega}}_b\right]_\times \mathbf{t}_c^b. \tag{28}$$

On the other hand, for a homogeneous feature point $\overline{\mathbf{p}} = \begin{bmatrix} x/z & y/z & 1 \end{bmatrix}^{\mathrm{T}}$ with an inverse depth $\lambda$, its velocity in the camera frame can be expressed in terms of the velocity of the camera, as follows,

$$\boldsymbol{v}^c = -[\mathbf{R}_b^c \tilde{\boldsymbol{\omega}}_b]_\times \frac{1}{\lambda} \overline{\mathbf{p}} - \mathbf{R}_b^c \mathbf{R}_w^b \mathbf{v}_c^w. \tag{29}$$

As shown in Fig. 3, to relate the 3D velocity of the feature to its 2D velocity $\overline{\boldsymbol{v}}$ on the normalized plane [27], we can derive the following relationship

$$\overline{\boldsymbol{v}} = \mathbf{A}\boldsymbol{v}^c, \tag{30}$$

where

$$\mathbf{A} = \begin{bmatrix} \lambda & 0 & -x\lambda^2 \\ 0 & \lambda & -y\lambda^2 \end{bmatrix}. \tag{31}$$

In the frontend of VINS-MONO, features are extracted using the optical flow method, and during this process, the 2D velocity $\tilde{\overline{\boldsymbol{v}}}$ of the features on the normalized plane can be observed. Then, the residual of the feature velocity can be constructed as

$$r_{vel} = \overline{\boldsymbol{v}} - \tilde{\overline{\boldsymbol{v}}}. \tag{32}$$

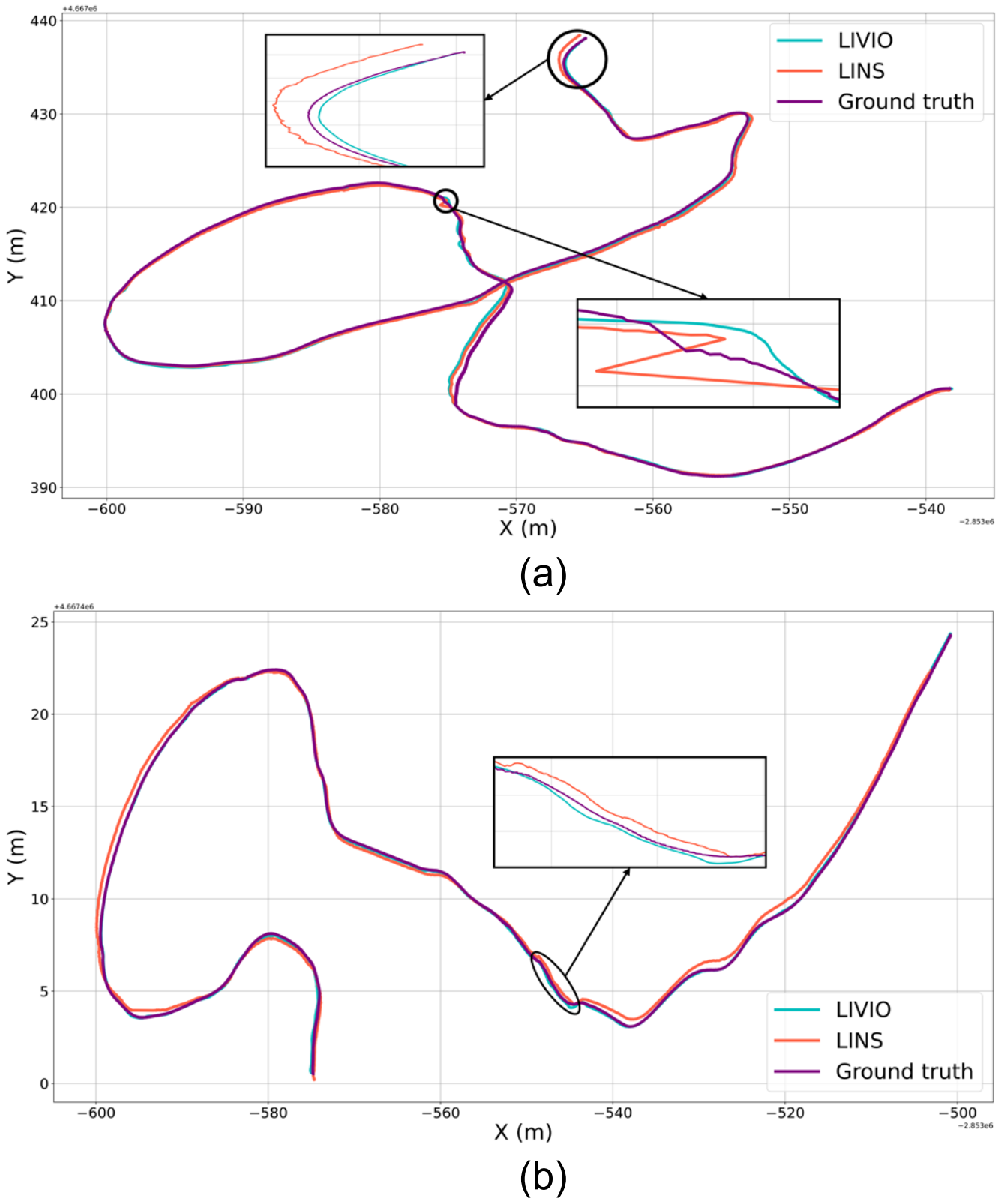

Fig. 5. Estimated trajectories for (a) *gate_02* and (b) *gate_03* as a comparison of LIVIO and LINS.

The corresponding jacobian is

$$\mathbf{J}_{vel} = \begin{bmatrix} \dfrac{\partial r_{vel}}{\partial \mathbf{R}_b^w} & \dfrac{\partial r_{vel}}{\partial \mathbf{v}_b^w} & \dfrac{\partial r_{vel}}{\partial \mathbf{t}_c^b} & \dfrac{\partial r_{vel}}{\partial \mathbf{R}_c^b} & \dfrac{\partial r_{vel}}{\partial \lambda} \end{bmatrix}, \tag{33}$$

where

$$\begin{aligned}
&\frac{\partial r_{vel}}{\partial \mathbf{R}_b^w} = -\mathbf{A}\mathbf{R}_b^c \left[ \left[ \mathbf{R}_w^b \mathbf{v}_b^w \right]_\times + \left[ \tilde{\boldsymbol{\omega}}_b \right]_\times \left[ \mathbf{R}_w^b \mathbf{t}_c^b \right]_\times \right], \\
&\frac{\partial r_{vel}}{\partial \mathbf{v}_b^w} = -\mathbf{A}\mathbf{R}_b^c \mathbf{R}_w^b, \\
&\frac{\partial r_{vel}}{\partial \mathbf{t}_c^b} = -\mathbf{A}\mathbf{R}_b^c \mathbf{R}_w^b \left[ \mathbf{R}_b^w \tilde{\boldsymbol{\omega}}_b \right]_\times, \\
&\frac{\partial r_{vel}}{\partial \mathbf{R}_c^b} = -\mathbf{A} \left\{ \begin{aligned} &\left[ \left[ \mathbf{R}_b^c \tilde{\boldsymbol{\omega}}_b \right]_\times \frac{1}{\lambda} \overline{\mathbf{p}} \right]_\times \\ &- \left[ \mathbf{R}_b^c \tilde{\boldsymbol{\omega}}_b \right]_\times \left[ \frac{1}{\lambda} \overline{\mathbf{p}} \right]_\times \\ &+ \left[ \mathbf{R}_b^c \mathbf{R}_w^b \mathbf{v}_c^w \right]_\times \end{aligned} \right\}, \\
&\frac{\partial r_{vel}}{\partial \lambda} = \mathbf{B}\mathbf{R}_b^c \mathbf{R}_w^b \mathbf{v}_c^w,
\end{aligned} \tag{34}$$

and

$$\mathbf{B} = \begin{bmatrix} -1 & 0 & x\lambda \\ 0 & -1 & y\lambda \end{bmatrix}. \tag{35}$$

Then, based on the residual (32) and Jacobian (33), the feature velocity factor can be added to the factor graph of VINS-MONO. The final form of the factor graph is shown in Fig. 2, which includes the prior factor, visual reprojection factor, IMU preintegration factor, lidar odometry factor, and feature velocity factor. Therefore, our cost function is

$$\min \left\{ \begin{aligned} &\left\| r_{prior} \right\|^2 + \sum \left\| r_{\mathcal{B}} \right\|_{\mathbf{P}_{\text{imu}}}^2 + \sum \alpha \left\| r_{\mathcal{C}} \right\|_{\mathbf{P}_{\text{visual}}}^2 \\ &+ \sum \left\| r_{odom} \right\|_{\mathbf{P}_{\text{odom}}}^2 + \sum \left\| r_{vel} \right\|_{\mathbf{P}_{\text{vel}}}^2 \end{aligned} \right\}, \tag{36}$$

where $\mathcal{B}$ is the set of IMU preintegration measurements in the sliding window, $\mathcal{C}$ is the set of features, $\alpha$ is the Cauchy robust function used to suppress outliers. $\mathbf{P}_{\text{odom}}$ can be obtained from the posterior covariance of the pose output by IESKF, while $\mathbf{P}_{\text{vel}}$ represents the covariance of the feature velocity, which is empirically determined.

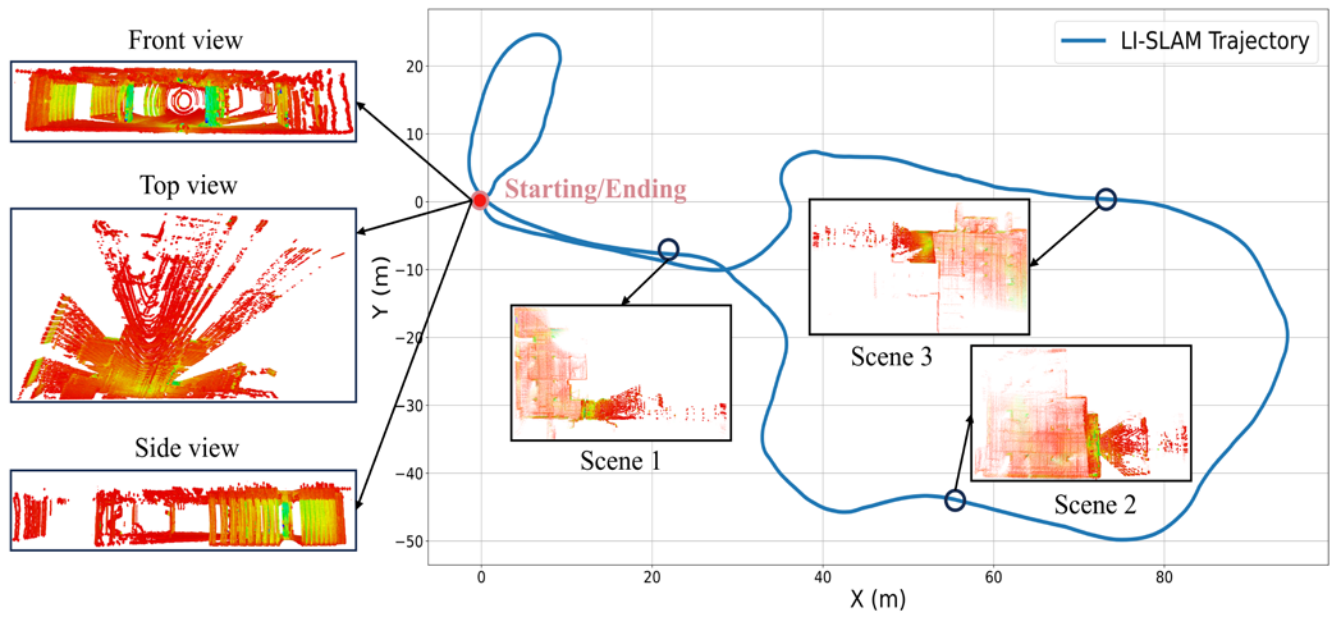

Fig. 6. The trajectory and three orthogonal views of Ouster OSDome.

# IV. EXPERIMENTS

We now describe a series of experiments to validate the proposed framework. All methods are implemented in C++ and executed using ROS noetic in Ubuntu 20.04.

## *A. The Validation of LI-SLAM*

First, we validate the performance of the proposed LI-SLAM on the M2DGR [28] public dataset. Since the RPE metric indicates the inter-frame drift of positioning results, we compare the RPE of various methods, including LIO-SAM, LVI-SAM, LINS, $I^2$EKF-LO, and our proposed method. M2DGR provides ground truth in the TUM [29] format, so we store the trajectory in this format and compare it with the ground truth to compute the Root Mean Square Error (RMSE) of the RPE. The detailed results are shown in Table II.

Among the five methods, LVI-SAM exhibits the worst overall performance. On the one hand, LVI-SAM requires maintaining a global map, which grows larger over time, leading to longer optimization times between frames. If the optimization time exceeds the lidar cycle, the map optimization module may skip one or two frames of point clouds, resulting in discontinuous poses between frames and an increase in RPE. On the other hand, LVI-SAM tightly couples the results from VINS-MONO, meaning that if the performance of VINS-MONO is suboptimal, it can adversely affect the accuracy of LVI-SAM. As mentioned above, the camera is highly sensitive to low-light conditions, and in such scenarios, the errors of VINS-MONO tend to increase. This is evident in the performance of LVI-SAM on the *street_03* dataset, a low-light scene. Due to the increased errors in VINS-MONO, the RPE in LVI-SAM also increases significantly. In contrast, LIO-SAM demonstrates higher accuracy. As an LI-SLAM system, LIO-SAM operates independently of the camera, ensuring good performance even in low-light conditions. However, in certain scenarios, it still lags behind the other three methods. The best localization performance is achieved by our proposed LI-SLAM system, which delivers optimal performance on almost all datasets, except for *street_03* and *street_04*, where LINS slightly outperforms our method. For the other datasets, the RPE of our proposed method is approximately 2 cm better. As for $I^2$EKF-LO, its performance closely matches ours across all datasets, except for *rotation_01*, where its accuracy is about 2 cm worse than ours.

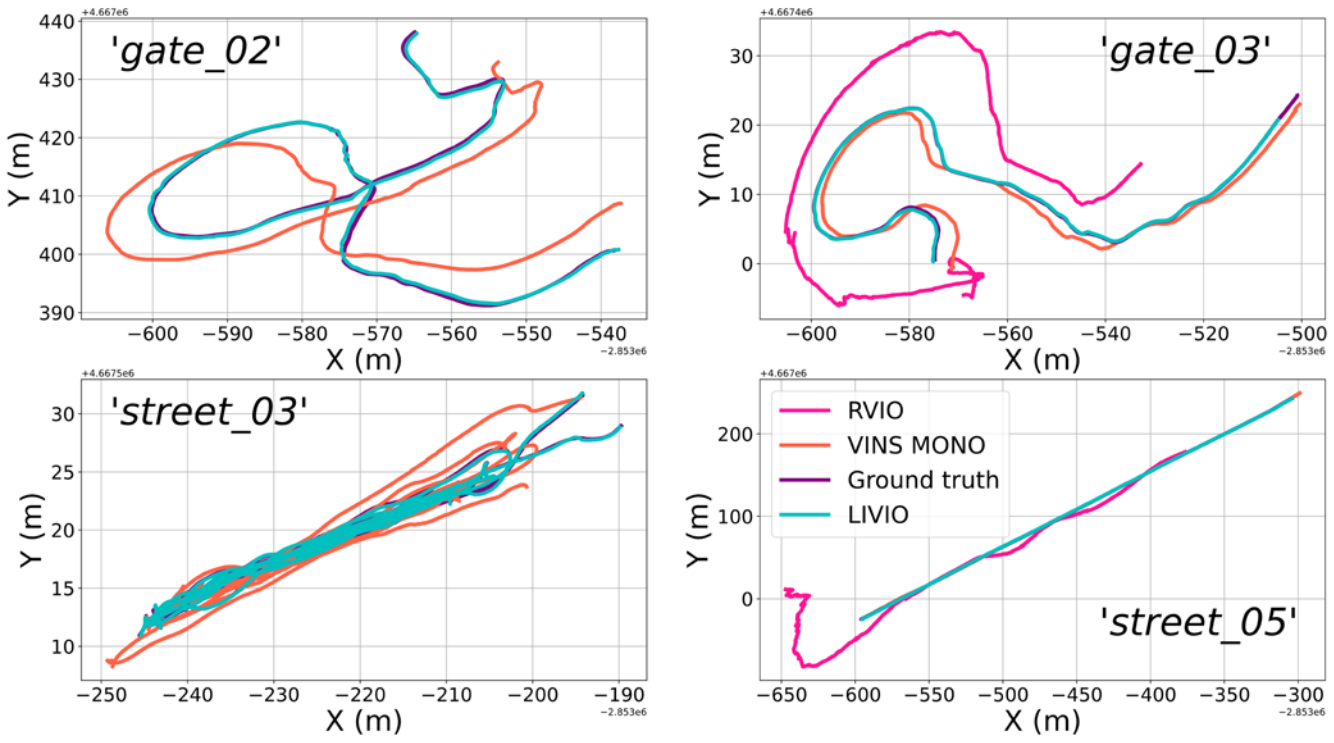

Fig. 7. Trajectories of RVIO, VINS-MONO, Ground truth and LIVIO.

In conclusion, our evaluation of localization accuracy on multiple datasets from M2DGR demonstrates that the proposed LI-SLAM system achieves near-optimal performance.

## *B. The Time Consumption of Various LI-SLAM*

We compare the backend time consumption of four methods, including LIVIO (only LI-SLAM), LIO-SAM, LINS, and $I^2$EKF-LO. A quantitative analysis is performed on three datasets from M2DGR, *gate_01*, *gate_02*, and *gate_03*, and the results are shown in Fig. 4. As mentioned earlier, LIO-SAM is an optimization-based lidar odometry, and its backend requires iterative optimization based on scan-to-map results to compute the pose. As a result, it exhibits the highest time consumption among the four methods.

The second-highest time consumption is observed in $I^2$EKF-LO, which, except for *gate_03*, shows time complexity just below that of LIO-SAM in *gate_01* and *gate_02*. As a filter-based SLAM system, $I^2$EKF-LO has lower time consumption compared to optimization-based methods. However, its time complexity is still relatively higher compared to LINS and LIVIO. The primary reason for this is that $I^2$EKF-LO introduces a dual-iteration approach, introducing an additional iteration compared to the original IEKF, thus increasing time consumption.

In contrast, LINS consumes less time, as it does not require the extra prediction iteration seen in $I^2$EKF-LO. Among the three datasets, the method with the lowest time consumption is our proposed LIVIO approach. Since LIVIO is based on NDT registration with a sub-map, it does not require maintaining a global map like the other three methods, significantly reducing time consumption. Furthermore, we implement lidar odometry based on IESKF, which, compared to optimization-based methods, also results in lower time complexity.

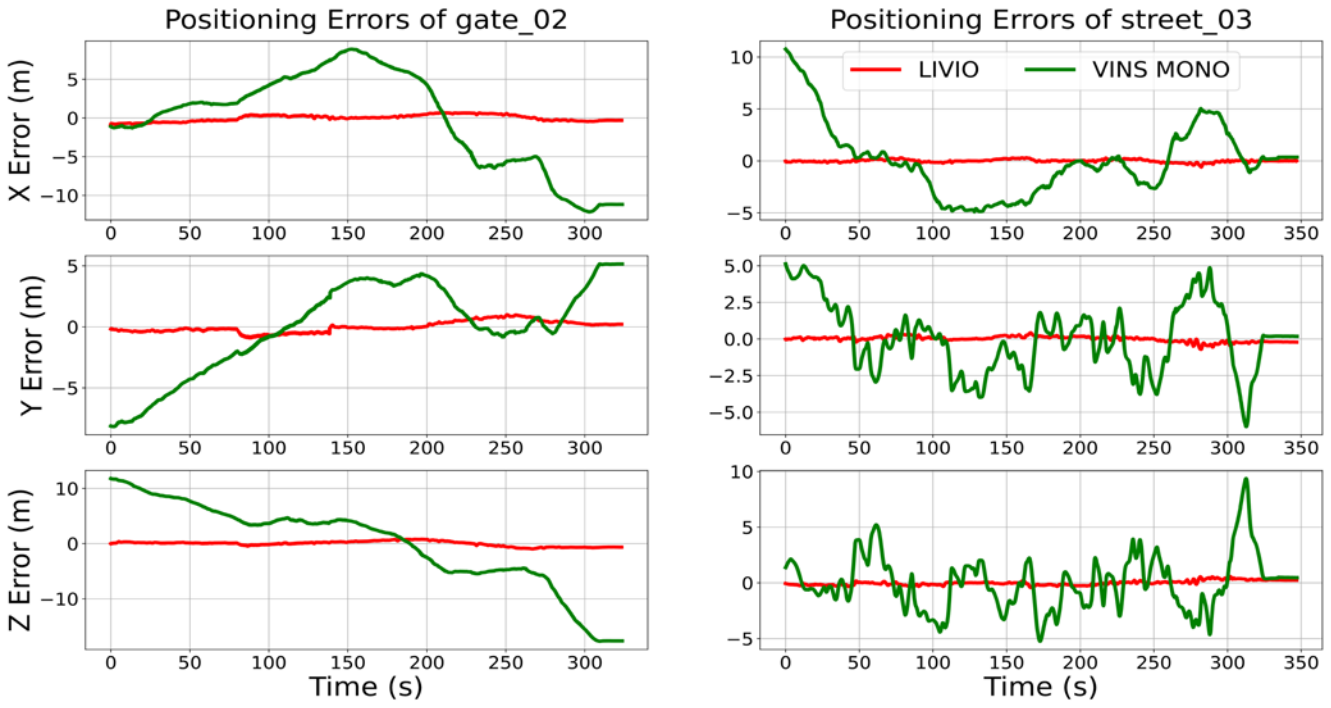

Fig. 8. The positioning errors of VINS-MONO and LIVIO on *gate_02* and *street_03*.

## *C. Trajectory Comparison of LIVIO and LINS*

In previous experiments, we demonstrated that LINS outperforms both LIO-SAM and $I^2$EKF-LO in terms of RPE and time consumption. Therefore, in this section, we further compare the trajectories of our proposed LI-SLAM and LINS on public datasets, with the results shown in Fig. 5. Our proposed method outperforms LINS on *gate_02*. Specifically, we zoom in on certain trajectory details where LINS shows sharp spikes in some trajectories, leading to a less smooth path. Additionally, near the end of the trajectory, the localization result of LINS deviates further from the ground truth. A similar issue occurs in *gate_03*, where LINS also exhibits larger localization errors and a less smooth trajectory. In contrast, our proposed LIVIO achieves better performance, with a smoother trajectory and smaller localization error.

## *D. LI-SLAM for Ouster OSDome Data*

Since M2DGR captures data from mechanical lidars, the previous experimental results provide a quantitative evaluation of the algorithm on such sensors. To test the generalizability of LI-SLAM across different lidar types, we use the Ouster OSDome to collect real-world data, with the starting and ending points being nearly identical. Unlike traditional mechanical lidars, the Ouster OSDome is a digital lidar that provides a full hemispherical field of view up to 20 meters. Its scan lines are shown in Fig. 6, which displays three orthogonal views of point clouds collected using the Ouster OSDome.

Due to the difference in scanning mechanism, LIO-SAM, LINS, and $I^2$EKF-LO fail to operate with data collected from the Ouster OSDome. These methods rely on feature points extracted from specific scan lines, and for the concentric circular scan lines of the Ouster OSDome, they fail during feature point extraction. In contrast, our method, based on NDT registration, does not require feature extraction, making it capable of running efficiently on different lidar types. Additionally, we provide the sub-map and source point clouds for three different scenes. The lighter-colored point clouds represent the sub-map we maintain, while the darker-colored ones are the source point clouds. As shown in the figure, the localization results computed by our LI-SLAM method closely match the actual collected path, demonstrating not only its broader applicability but also its minimal localization error.

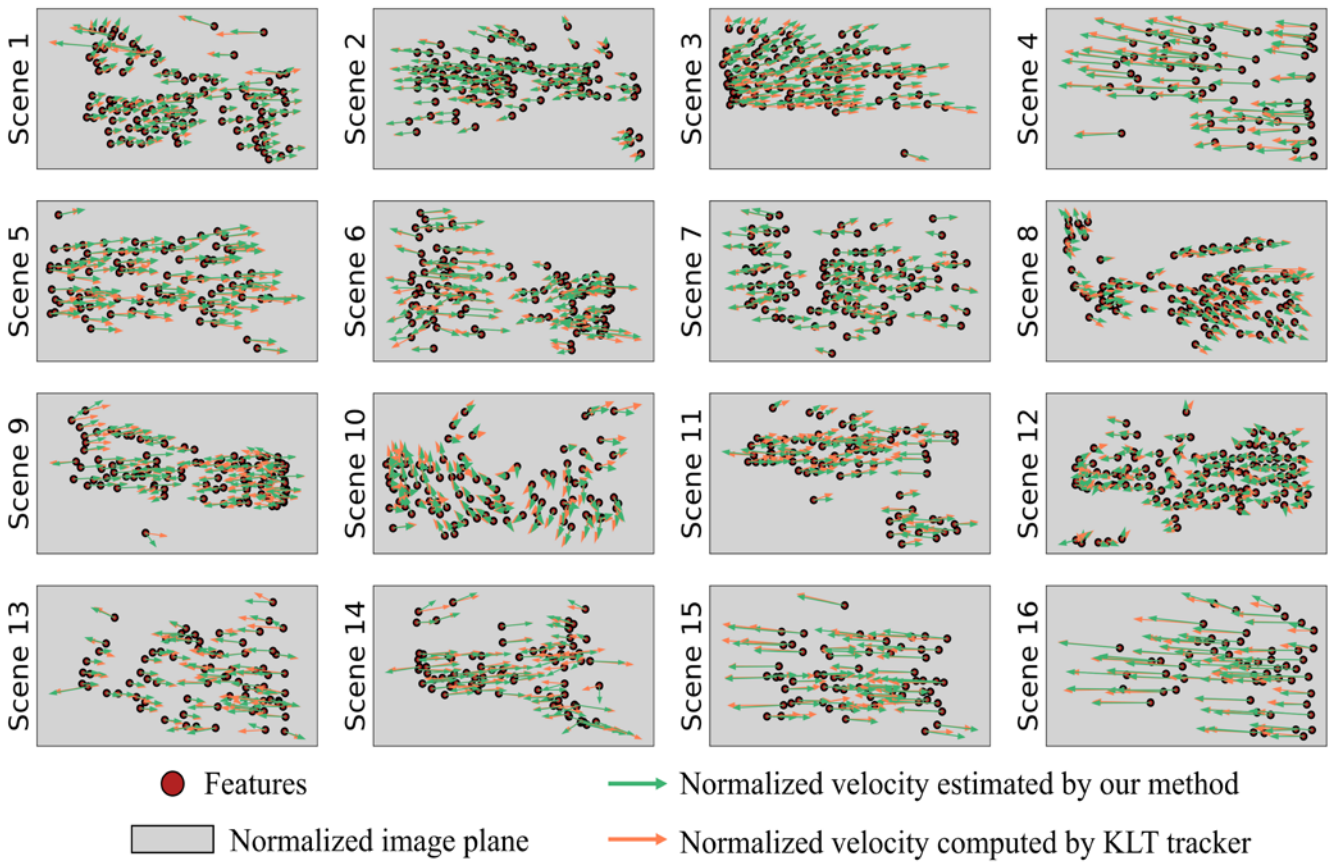

Fig. 9. A comparison between the normalized velocity computed by the KLT tracker and estimated by our method at sixteen different scenes.

## *E. Lidar Odometry Factor Evaluation*

To evaluate the impact of the lidar odometry factor on VI-SLAM, we assess different VI-SLAM algorithms on four datasets: *gate_02*, *gate_03*, *street_03*, and *street_05*. The algorithms tested include RVIO, VINS-MONO, ground truth, and LIVIO. It should be noted that we initially planned to include a comparison with the ORB-SLAM3 trajectory. However, due to its limited robustness, it is unable to compute the trajectory correctly on the M2DGR dataset. Therefore, we exclude ORB-SLAM3 from the comparison. Since the trajectories provided by the ground truth and each algorithm are in different frames, we use the Umeyama method in *evo* to align the trajectories with the ground truth, as shown in Fig. 7.

It is clear that RVIO performs the worst. We only plot its trajectories for *gate_03* and *street_05*, where the positioning errors are large. Additionally, RVIO fails to produce meaningful results for *gate_02* and *street_03*, as the features detected in these datasets are of very poor quality, leading to poor localization results. In contrast, VINS-MONO demonstrates significantly better performance. It can compute trajectories across all four datasets, and the results align reasonably well with the ground truth. However, the performance on *gate_02* and *street_03* is still suboptimal. The primary reason is that both datasets are collected in low-light conditions. As mentioned earlier, in such environments, the camera struggles to detect good features, which significantly degrades VI-SLAM performance. Moreover, occasional image loss during data collection further degrades the localization results.

In comparison, our proposed method, LIVIO, delivers the best performance, consistently showing excellent results across all four datasets. Regardless of the scenario, the inclusion of the lidar odometry factor enables the VI-SLAM system to produce accurate results. Even in low-light or texture-poor environments, where the camera performance deteriorates, the lidar still accurately detects the depth information. This complementary data from the lidar helps maintain the precision

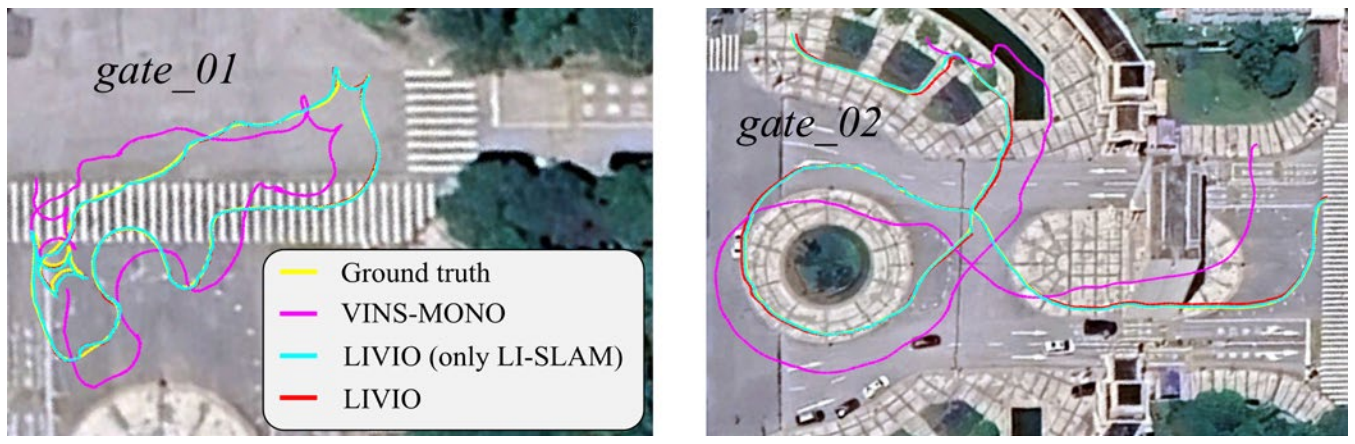

Fig. 10. The trajectories of ground truth, VINS-MONO, LIVIO (only LI-SLAM), and LIVIO on Google Earth.

and robustness of our localization system.

To quantitatively analyze the localization accuracy of VINS-MONO and LIVIO, we also plot the localization errors for both methods on *gate_02* and *street_03*, as shown in Fig. 8. It is evident that the localization errors of VINS-MONO along the $x$ and $z$ axes exceed 10 meters, which is unacceptable for a high-precision localization system. In contrast, the localization errors of LIVIO are much smaller, with the maximum error along each axis not exceeding 1 meter. This highlights the significant improvement brought by the lidar odometry factor, proving that its inclusion is both highly effective and essential.

## *F. Feature Velocity Factor Evaluation*

In this experiment, we evaluate the impact of incorporating feature velocity factors on the localization performance of our system. As previously described, we model the feature velocity factor by converting the velocities of features in the camera frame to the normalized image frame using the states of our system. The first experiment we conduct is to verify the consistency between the normalized velocity obtained through our algorithm and the velocity computed using the Kanade-Lucas-Tomasi (KLT) tracker. As shown in Fig. 9, we compare the velocity fields across sixteen different scenes. The green arrows represent the velocity field of features in the normalized plane, estimated by our algorithm, while the orange arrows represent the velocity field computed by the KLT tracker in the frontend. Since vehicle motion results from coupled translation and rotation, these sixteen scenes include both translational and rotational motions for thorough testing. From the results, we observe that, whether the motion is translational or rotational, the velocity fields of features estimated by our algorithm show a high degree of consistency with those computed by the KLT tracker. This demonstrates that the incorporation of the feature velocity factor not only helps constrain translational drift but also reduces rotational errors.

We then plot the trajectories of LIVIO on Google Earth, as shown in Fig. 10. Similar to the previous conclusion, the performance of VINS-MONO is the poorest, and a detailed analysis can be found in the previous section. We also plot the results for LIVIO (only LI-SLAM), and it is evident that the performance of LI-SLAM alone is slightly better than that of LIVIO with both the odometry and feature velocity factors. The reason for this is that the original VI-SLAM system, VINS-MONO, exhibits significant localization errors. By adding two factors to the factor graph, we correct the errors in VINS-MONO. Therefore, although our algorithm greatly improves the localization accuracy of VI-SLAM, the precision of VI-SLAM never exceeds that of LI-SLAM and it only approaches the precision of LI-SLAM as closely as possible.

## V. Conclusion

In this paper, we propose a versatile Lidar-Visual-Inertial Odometry (LIVIO), which consists of a loosely coupled combination of LI-SLAM and VI-SLAM. The LI-SLAM component is implemented using IESKF and is divided into prediction and update stages. The prediction stage is modeled using midpoint integration, while the update stage is based on NDT registration, which involves matching sub-maps and iteratively computing the states of our system. Unlike other LI-SLAM systems, our implementation does not require maintaining a full scene map, resulting in reduced time consumption and consequently smaller RPE. Additionally, since our LI-SLAM does not depend on extracting features from lidar scan lines, our approach is more widely applicable. On the other hand, our VI-SLAM system incorporates the LI-SLAM results as a lidar odometry factor into the factor graph to compensate for the lower accuracy of VI-SLAM in positioning. Furthermore, we associate the 3D velocity of features in the camera frame with their 2D velocity on the normalized plane, forming a feature velocity factor that is added to the VI-SLAM backend, which can help constrain translational and rotational drift during operation. Comprehensive experiments demonstrate that the proposed LIVIO performs excellently across all scenarios, achieving high accuracy, robustness, and real-time localization. In future work, we plan to integrate additional sensor data into the system to improve positioning accuracy, while implementing an incremental NDT approach to reduce time consumption.